\documentclass[cameraready]{Interspeech}

\title{Larynx segmentation in mid-sagittal speech production real-time MRI}

\author[affiliation={1},correspondingauthor]{Yubin}{Zhang}
\author[affiliation={2}]{Xuan}{Shi}
\author[affiliation={2}]{Kevin}{Huang}
\author[affiliation={2}]{Prakash}{Kumar}
\author[affiliation={2}]{Kevin}{Lee}
\author[affiliation={1}]{Louis}{Goldstein}
\author[affiliation={2}]{Krishna}{Nayak}
\author[affiliation={1,2}]{Shrikanth}{Narayanan}

\address{
    $^1$ Department of Linguistics, University of Southern California, USA\\
    $^2$ Ming Hsieh Department of Electrical and Computer Engineering, University of Southern California, USA
}

\email{yubinzha@usc.edu}


\usepackage{comment}

\begin{document}

\maketitle

\begin{abstract}
The spatiotemporal dynamics and coordination of laryngeal movements remain incompletely characterized. This study introduces a larynx segmentation and analysis pipeline for mid-sagittal speech production real-time MRI using Mask2Former, combining supervised learning with semi-supervised refinement. Our results suggest sufficient segmentation performance with $\sim$33–79 annotations per participant ($\sim$25–60\% of 794 training samples / 6 participants) using a 5\% marginal gain threshold.  Additional annotations beyond this yield diminishing returns. Semi-supervised learning achieves modest improvements but sometimes degrades performance and cannot reach the fully supervised upper bound. Results from a sample phonetic study on Mandarin tones demonstrate the capability of mid-sagittal speech production real-time MRI to capture spatiotemporal laryngeal dynamics, including both intrinsic and extrinsic pitch control and laryngeal constriction mechanisms. The proposed pipeline opens new avenues for studying laryngeal behaviors in linguistic contrasts such as voicing, tone, and phonation types using real-time MRI. Code repository: \url{https://github.com/pkuzyb/larynx_segmentation}.
\end{abstract}

\section{Introduction}
The larynx plays a central role in regulating voicing, phonation and pitch, which languages employ to distinguish linguistic meanings.
Existing phonetic research on the larynx primarily relies on laryngography, laryngoscopy, laryngeal ultrasound and electromyography \cite{moisik2014study,brunelle2010laryngographic,garellek2014voice,kuang2014vocal,esposito2012acoustic,sagart1986tone, sugito1978electromyographic,erickson1993laryngeal}. Laryngography records vocal fold contact dynamics by measuring electrical impedance across the glottis, but it provides no direct information on the dynamic behaviors of specific glottal and laryngeal structures \cite{brunelle2010laryngographic,kuang2014vocal,garellek2014voice}. On the other hand, laryngeal ultrasound can capture some of this information, but it often suffers from limited image quality and restricted anatomical detail. Most phonetic studies using laryngeal ultrasound still largely focus on whole-larynx variables, such as larynx height \cite{schweizer2025laryngeal,moisik2014study}. Laryngoscopy, while providing clearer images, is invasive, requiring nasal probe insertion by a trained clinician. The speech materials used in laryngoscopic experiments are often limited, as some pharyngeal articulations, e.g., back vowels, can obstruct the laryngoscopic view. Most laryngoscopic research typically targets qualitative evaluations of glottal states (like phonation types or voicing) or laryngeal states (like laryngeal tube constriction) without quantitatively capturing their temporal dynamics \cite{moisik2014study,esling2014states,edmondson2006valves}.
Electromyography provides data on laryngeal muscle activity \cite{sagart1986tone, sugito1978electromyographic,erickson1993laryngeal}, but the dynamics of actual laryngeal movements can only be inferred indirectly.

 Advancements in real-time MRI provide a non-invasive modality for imaging various speech production behaviors, \cite{kumar2024state,lim2024speech,lingala2017fast}, including those of the larynx \cite{Ahmad2009235,oh2018act,oh2020focusing,otani2025investigating}. However, most speech MRI research focuses primarily on the supraglottal vocal tract or articulators. MRI-based laryngeal phonetic research remains in its early stages. Existing MRI work in the mid-sagittal plane has primarily been limited to measuring some broad features, like horizontal and vertical larynx movement \cite{oh2018act,otani2025investigating}, due to technical challenges for fine-grained laryngeal analysis. Automated articulator segmentation offers a key method for analyzing speech production dynamics in real-time MRI \cite{bresch2008region,zhang2025co,shi202575,toutios2019advances,zhang2025sentence,shi2024direct,huang2024analysis}, with deep-learning-based frameworks like U‑Net and Mask R‑CNN becoming increasingly common \cite{ribeiro2024automatic,ruthven2021deep,shi202575,erattakulangara2023automatic,valliappan2019improved,xie2022automatic,erattakulangara2020airway}. However, only a few segmentation methods include laryngeal structures \cite{ribeiro2024automatic,bresch2008region}. A more comprehensive automatic larynx segmentation and analysis pipeline for speech research remains to be developed.
 
Real-time MRI laryngeal imaging and analysis offer new opportunities to investigate linguistic laryngeal behaviors in phonetics/phonology and speech production. While many laryngeal actions underlying linguistic and sociolinguistic distinctions in pitch, voicing, and phonation are broadly identified, their fine-grained spatiotemporal properties and  coordinative relationships have yet to be systematically characterized. For instance, in tone and intonation research, it is well established that fundamental frequency (f0) reflects the contribution of multiple motor components, including intrinsic vocal fold tension adjustments, like cricothyroid-mediated stretching and stiffening, and extrinsic laryngeal movements such as larynx raising and lowering \cite{zhang2016cause,honda1995laryngeal}. If linguistic tone is modeled as an f0 task of vocal fold vibration \cite{gao2009gestural,mucke2012coupling}, one may hypothesize that it is implemented through coordinated intrinsic and extrinsic laryngeal components at a lower level; yet their spatiotemporal movement dynamics and synergistic relationships with respect to the f0 goal are not well investigated. Moreover, such laryngeal actions may themselves be hypothesized as spatiotemporal action units of phonological contrasts, analogous to vocal tract constriction gestures in articulatory phonology. For example, \cite{nissenbaum2010tones} hypothesizes that the four level tones of Cantonese can be represented by two independent articulatory maneuvers: intrinsic vocal fold tension adjustment (stretching vs. shortening) and extrinsic larynx height adjustment (raising vs. lowering). Based on the cine-MRI data from a single speaker, the two upper-register (Ying) tones (55 and 33) are produced with a higher larynx than the two lower-register (Yang) tones (22 and 21). Within each register, tones seem to be further distinguished by intrinsic vocal fold adjustments: 55 and 22 involve greater stretching than 33 and 21. However, because no detailed quantitative analysis is provided in this preliminary study, it remains an open question whether these two articulatory maneuvers underlying Cantonese level tones are employed consistently enough to be modeled as spatiotemporal gestures in their own right. Related evidence comes from Seoul Korean, where the tense–lax specification of an accentual-phrase–initial consonant conditions high versus low tonal registers across the whole phrase. The speech real-time MRI study by \cite{lee2018prosodic} reports that this register contrast corresponds closely to differences in larynx height movement. 

The present study introduces a deep-learning pipeline for larynx segmentation and analysis in mid-sagittal speech real-time MRI, utilizing the Mask2Former architecture \cite{cheng2021mask2former}. For the supervised component, we fine-tune a Mask2Former model pretrained on large-scale image datasets with our 0.55T real-time MRI speech data and expert labels. As in many biomedical imaging applications, linguistic-phonetic research using real-time MRI is constrained by the scarcity of expert-labeled data, which are labor-intensive and time-consuming to produce. Key questions we investigate are: how many annotations are needed to achieve satisfactory task performance and at what number do gains substantially decrease? The U-Net–based model in \cite{ruthven2021deep} uses 392 labeled images, while the Mask R-CNN–based model in \cite{ribeiro2024automatic} uses 1,127. A recent multi-modal segmentation model based on U-Net and transformer architectures \cite{jain2024multimodal} uses a large number of labels generated by a non-deep-learning algorithm \cite{bresch2008region}. However, all these studies do not systematically evaluate how dataset size affects model performance, leaving no guidance on the annotation effort needed for researchers. Moreover, these experiments use 3T or 1.5T MRI data, so the required amount of annotation for lower-field MRI data like our 0.55T dataset remains unknown. In addition, we investigate how a semi-supervised component may help to address the annotation scarcity issue in speech MRI segmentation. While previous work generally shows semi-supervised learning improves model performance especially in low-data settings \cite{tarvainen2017mean,hooper2023evaluating}, possible degradation has also been reported \cite{van2020survey,oliver2018realistic}. We implement a teacher-student framework based on the supervised fine-tuned weights. The teacher generates pseudo-labels for unannotated images, enabling the student model to learn from them \cite{tarvainen2017mean}. Our questions are: How much can semi-supervised learning narrow the gap to fully supervised performance in MRI larynx segmentation with limited labels? In addition, we illustrate the application of the larynx segmentation results through a sample phonetic study of laryngeal dynamics in Mandarin tone production. The results show that this method can capture various spatiotemporal patterns of laryngeal movements.

 \section{Methods}
\subsection{Dataset}
The mid-sagittal real-time MRI data are collected on a 0.55T scanner following a speech production protocol, with simultaneous audio and respiratory recordings (see \cite{kumar2024state,lim2024speech,zhang2025co,munoz2023evaluation,zhang2026articulatory} for more details). Participants’ head position is adjusted during setup to maximize laryngeal coverage by the speech coil and minimize tilt, facilitating selection of a mid-sagittal slice capturing key laryngeal structures.

The data have a spatial resolution of 2.3 × 2.3 mm² (104 × 104 pixels) and are reconstructed at a frame rate of 99 f/s. The dataset includes speakers of diverse tone languages, including Mandarin (Mnd), Cantonese (Cnt), Yoruba (Yrb) and Tswana (Tswn). The labeled dataset consists of MRI recordings from two Mandarin speakers and four Yoruba speakers performing tone and intonation tasks (word and sentence reading), along with larynx annotations. It is partitioned into training (794), validation (251), and test sets (235, see Table~\ref{tab:dataset_splits}). An additional unlabeled set (14,456) includes data from the Mandarin and Yoruba speakers present in the labeled training set, as well as from three Cantonese, three Tswana and five additional Mandarin speakers not included in the labeled training set. The data are collected from speech tasks such as tone and intonation for Yoruba and Tswana, and passage or spontaneous speech for Mandarin and Cantonese.

\begin{figure*}[!ht]
    \vspace{-35pt}
    \centering
\includegraphics[width=0.9\textwidth]{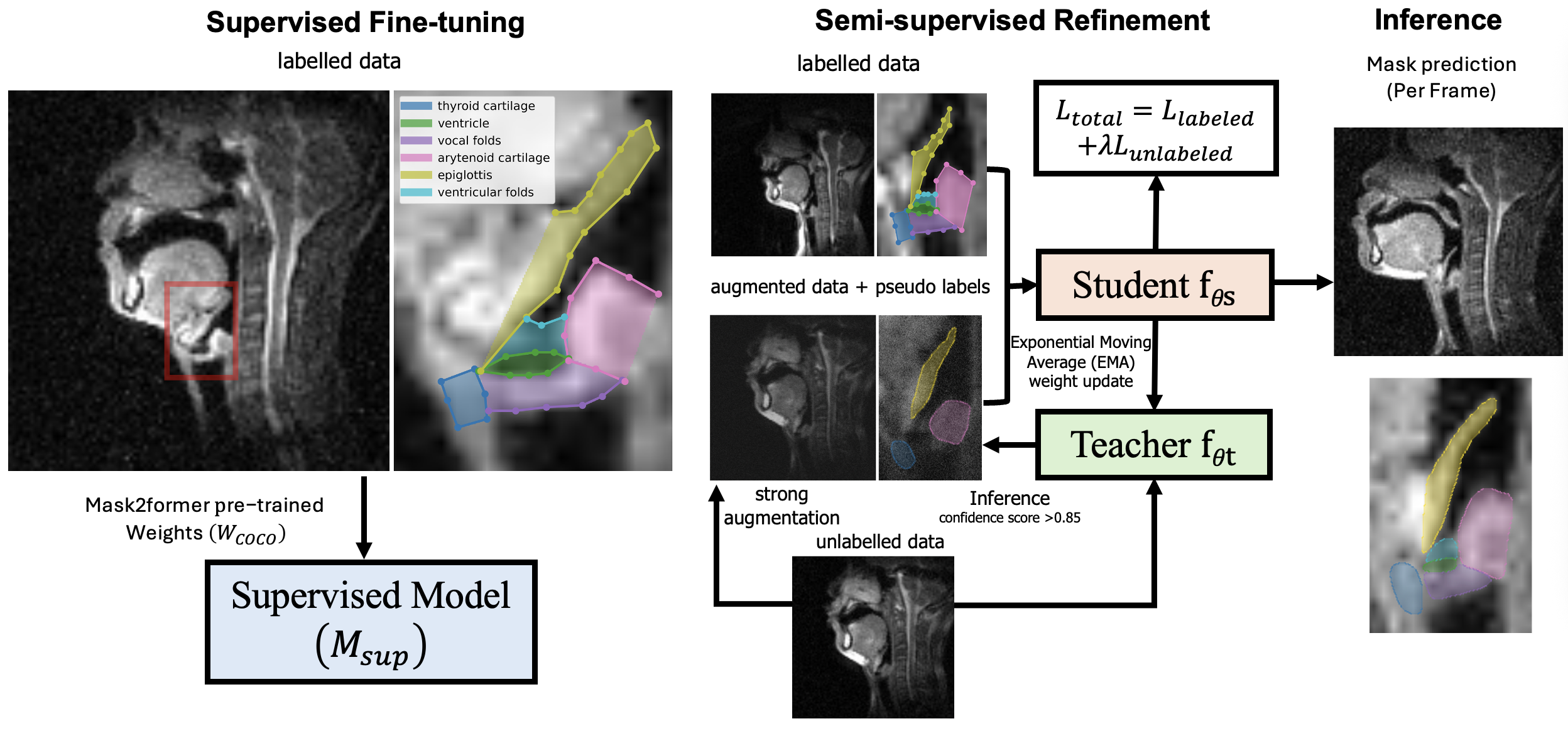}
    \vspace{-10pt}
    \caption{Illustration of larynx annotation and the model architecture.}
    \label{fig:flow}
    \vspace{-20pt}
\end{figure*}

The images in the labeled dataset are annotated by a  phonetician/speech scientist (see Figure \ref{fig:flow}, left panel). Keypoint boundaries are annotated for six laryngeal structures: thyroid cartilage, ventricle, vocal folds, arytenoid cartilages, epiglottis, and ventricular folds. The thyroid cartilage is marked as a closed contour extending from the upper to lower margins of the vocal folds. The precise shape of this structure is often unclear in speech MRI, but its relative position is most relevant for pitch control studies. Following \cite{ribeiro2024automatic}, we annotate it as a contour roughly parallel to the neck. The ventricle is annotated as a cavity-like contour between the thyroid and arytenoid cartilages. Single-line keypoints are used to annotate the lower vocal fold boundary, upper ventricular fold boundary, arytenoid cartilages and epiglottis. All these keypoint annotations are then transformed into binary masks. For the vocal folds, the mask is formed by connecting the lower ventricle points to the lower vocal fold boundary, and for the ventricular folds, the mask is formed by connecting the upper ventricle points to the upper ventricular folds boundary. For all other structures, the closed polygons formed by the boundary annotation are rasterized to generate the masks. Images and annotations are rescaled to 1024 × 1024 pixels before being fed into the model.
  \vspace{-10pt}
\begin{table}[!htb]
  \caption{Real-time MRI dataset splits}
  \vspace{-10pt}
  \label{tab:dataset_splits}
  \centering
  \scriptsize
  \setlength{\tabcolsep}{2.5pt}
  \begin{tabular}{l c c c}
    \toprule
    \textbf{Set} & \textbf{Speaker (ID, sex)} & \textbf{Language} & \textbf{\# Images} \\
    \midrule
    Training   & 01M, 10M                          & Mnd  & 146, 73            \\
               & 02F, 03F, 05F, 07F                & Yrb    & 139, 157, 144, 135     \\
    \midrule
    Validation & 07M                               & Mnd  & 95                  \\
               & 06F                               & Yrb    & 156                 \\
    \midrule
    Test       & 03M                               & Mnd  & 88                 \\
               & 08F                               & Yrb    & 147                \\
    \midrule
    Unlabeled  & 01M, 10M                           & Mnd  & 855, 855            \\
               & 02F, 06F, 08M, 12F, 13M           & Mnd  & 855, 855, 855, 855, 855 \\
               & 02F, 03F, 05F, 07F                 & Yrb    & 861, 864, 792, 803 \\
               & 02F, 04M, 05F                       & Cnt    & 855, 855, 855         \\
               & 02M, 03F, 08F                       & Tswn   & 868, 850, 868         \\
    \bottomrule
  \end{tabular}
  \vspace{-20pt}
\end{table}

\subsection{Model and evaluation}
We use the Mask2Former architecture with a ResNet‑50 backbone \cite{cheng2021mask2former}. The model is initialized with pretrained weights from the large‑scale COCO (Common Objects in Context) dataset \cite{lin2015microsoftcococommonobjects}, providing feature representations learned from diverse natural images that can be fine-tuned for the larynx semantic segmentation task in MRI. This fully supervised training stage is conducted using the Detectron2 engine \cite{wu2019detectron2}.

To leverage the large amount of unlabeled data, we implement a semi-supervised refinement stage using a Mean Teacher–style framework \cite{tarvainen2017mean}. A teacher model, initialized with weights from the fully supervised baseline, generates pseudo-labels for unlabeled images, while the student model is trained on these pseudo‑labels and images alongside the labeled data. The teacher predictions are made on weakly augmented unlabeled images (resizing only), and only those exceeding a confidence threshold of 0.85 are retained as pseudo-labels for supervising the student. The student receives the same unlabeled images but with strong augmentations \cite{sohn2020fixmatch}, including random Rician noise and blur.\begingroup
\setlength{\abovedisplayskip}{2pt}   
\setlength{\belowdisplayskip}{2pt}   
The student is optimized via backpropagation, while the teacher model weights $\theta_T$ are updated as an Exponential Moving Average (EMA) of the Student weights $\theta_S$ with smoothing coefficient $\alpha = 0.999$:
\begin{align}
    \theta_{T,t} &= \alpha \, \theta_{T,t-1} + (1 - \alpha) \, \theta_{S,t}
\end{align}
The student is trained with a composite loss function, with a weight factor $\lambda = 0.5$ :
\begin{align}
    L_{\text{total}} &= L_{\text{labeled}} + \lambda \, L_{\text{unlabeled}}
\end{align}
\endgroup
To examine the effects of dataset size, we run the same pipeline using different fractions of each participant’s annotations (different labeled data \% conditions): 1\%, 2.5\%, 5\%, 7.5\%, 10\%, 25\%, 50\%, 75\%, and 100\%.
Final model performance is evaluated on the test set using Average Precision (AP) and Dice Similarity Coefficient (DSC). The AP measures how well a model balances precision (few false positives) and recall (few missed true objects), with a higher value indicating better overall detection and segmentation performance. The DSC measures overlap between predicted and ground-truth masks, with higher values indicating better segmentation quality and boundary agreement. 
\subsection{Phonetic analysis}
We demonstrate the application of the method by analyzing the audio and MRI data from four Mandarin speakers performing a tone production task (192 tokens, 4 speakers x 6 syllables [pa], [p\textsuperscript{h}a], [ma], [ta], [t\textsuperscript{h}a], [na], and [la] X 4 tones X 2 repetitions). 

The f0 trajectory is extracted from the audio using Praat's autocorrelation algorithm implemented in Parselmouth \cite{jadoul2018introducing}. For MRI analysis, predicted masks are generated per frame using the final semi-supervised weights of 25\% and 100\% conditions to visualize whether they yield qualitatively different results. Five laryngeal variables are analyzed: vocal fold length, larynx height, thyroid angle, vertical ventricle distance and aryepiglottic distance. Vocal fold length, a key determinant of f0 \cite{zhang2016mechanics}, is estimated as the extent of the vocal fold mask along its anterior–posterior axis, derived using PCA. Larynx height is calculated as the average y-coordinate of all the masks. Vertical larynx movement has been suggested to contribute to f0 control by modulating vocal fold length and vertical tension \cite{hong2015effects,honda1999role}. The thyroid angle is measured as the tilt of the vertical PCA-derived axis of the thyroid cartilage relative to the horizontal image axis. This measure is intended to approximate cricothyroid rotation, where forward thyroid tilt (smaller angle) lengthens the vocal folds and raises f0 \cite{zhang2016cause,honda1995laryngeal}. The vertical ventricle distance is defined as the average vertical gap across the ventricle air space, measured parallel to the same vertical thyroid axis by sampling multiple slices. This measure is expected to decrease in laryngeal constriction involving ventricular incursion, where the ventricular folds are medially adducted and approximate over vocal folds \cite{moisik2014study,edmondson2006valves}. The aryepiglottic distance is calculated as the mean gap between the epiglottis and arytenoid cartilages across slices along the ventricle’s anterior–posterior axis, defined by its leftmost and rightmost points. This measure also reflects laryngeal constriction, capturing mechanisms such as aryepiglottic sphinctering \cite{moisik2014study,edmondson2006valves}. 

To visualize the f0 and laryngeal time series for each tone, laryngeal measures are linearly interpolated to align with the timestamps of f0 for each production trial. The time axis is normalized to 15 equally spaced points, and the average f0 and laryngeal trajectories are calculated across all tokens.

\section{Results and discussion}
\subsection{Larynx segmentation performance}
\begin{figure}[!ht]
  \centering
   \vspace{-15pt}
  \setlength{\abovecaptionskip}{5pt}  
  \setlength{\belowcaptionskip}{5pt}  
  \includegraphics[width=\linewidth]{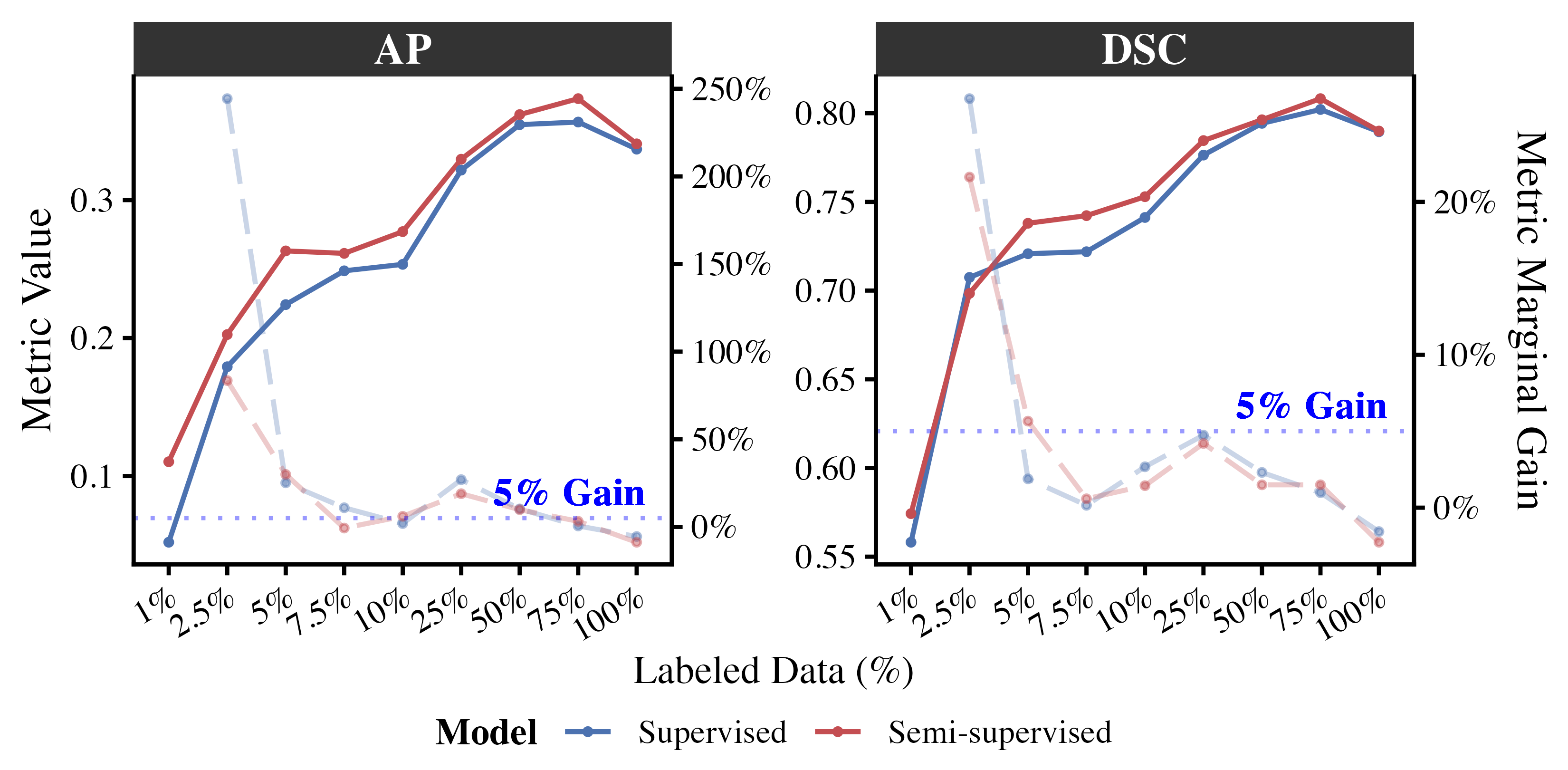}
    \vspace{-15pt}
  \caption{Solid lines: AP and DSC scores (left y axis) by labeled data \% (x axis) and model (supervised, red vs semi-supervised, blue). Transparent lines: marginal gain over the previous (right y axis). Dotted line: 5\% marginal gain threshold.}
  \label{fig:segresult}
  \vspace{-15pt}
\end{figure}

Figure \ref{fig:segresult} shows the AP and DSC scores as a function of the labeled training data portion. Both AP and DSC increase sharply in the low-data region, but their growth slows as the labeled data portion becomes larger. The AP margin gain drops below a 5\% threshold once about 60\% of the labeled data is used, while for DSC, its margin gain falls below 5\% after roughly 25\% of the labeled data. These results suggest that, beyond roughly $\sim$33–79 annotations per speaker, the returns diminish substantially using a 5\% marginal gain threshold. While additional performance gains after 60\% may still be relevant in clinical settings, they may be less critical for linguistic-phonetic research. Figure \ref{fig:segresult} also shows that semi-supervised learning improves performance over supervised baseline mostly in low- to mid-data conditions. The semi-supervised gain diminishes as more labeled data becomes available. This pattern aligns with findings reported in prior semi-supervised work \cite{tarvainen2017mean,hooper2023evaluating}. However, the semi-supervised boost is overall modest and cannot replace high-quality annotations. Moreover, our results seem to show degraded semi-supervised performance over supervised performance under the 2.5\% data condition for DSC. 

Table \ref{tab:lary_metric} presents the scores and semi-supervised gains for each structure, averaged across labeled data \% conditions. The larger structures like arytenoid cartilage, epiglottis, and vocal folds achieve higher scores than smaller ones like ventricle and ventricular folds. The difficulty in segmenting the latter two structures may also be due to their more deformable shapes. Thyroid cartilage is the most challenging one, as its shape cannot be clearly determined in most existing real-time speech MRI data. The current results highlight the challenge of laryngeal segmentation, which involves much smaller structures compared with the vocal tract segmentation task. For semi-supervised gains, the arytenoid and ventricular folds show slight decrease in DSC performance. Potential performance degradation is a major concern in the semi-supervised learning literature \cite{van2020survey}. Understanding the conditions that cause it and developing more robust algorithms will be crucial to addressing this issue.
\begin{table}[ht]
\vspace{-10pt}
\centering
\setlength{\abovecaptionskip}{3pt}
\setlength{\belowcaptionskip}{3pt}
\caption{Model Performance and SSL Gains by Structure}
\scriptsize
\setlength{\tabcolsep}{3pt}
\label{tab:lary_metric}
\begin{tabular}{lcccc}
\toprule
\textbf{Structure} & \textbf{AP $\uparrow$} & \textbf{DSC $\uparrow$} & \textbf{AP$_{\text{SSL gain}}$} & \textbf{DSC$_{\text{SSL gain}}$} \\
\midrule
Arytenoid Cartilage & 0.527 & 0.861 & 0.0209  & -0.00353 \\
Epiglottis          & 0.320 & 0.781 & 0.00232 & 0.00452 \\
Vocal Folds         & 0.302 & 0.779 & 0.0398  & 0.0142 \\
Ventricular Folds   & 0.144 & 0.670 & 0.0141  & -0.00829 \\
Ventricle           & 0.133 & 0.660 & 0.0332  & 0.0300 \\
Thyroid Cartilage   & 0.125 & 0.656 & 0.0184  & 0.0118 \\
\bottomrule
\end{tabular}
\vspace{-15pt}
\end{table}

\subsection{Laryngeal dynamics of Mandarin tones}
\begin{figure}[!ht]
  \vspace{-17pt}
  \centering
  \includegraphics[width=\linewidth]{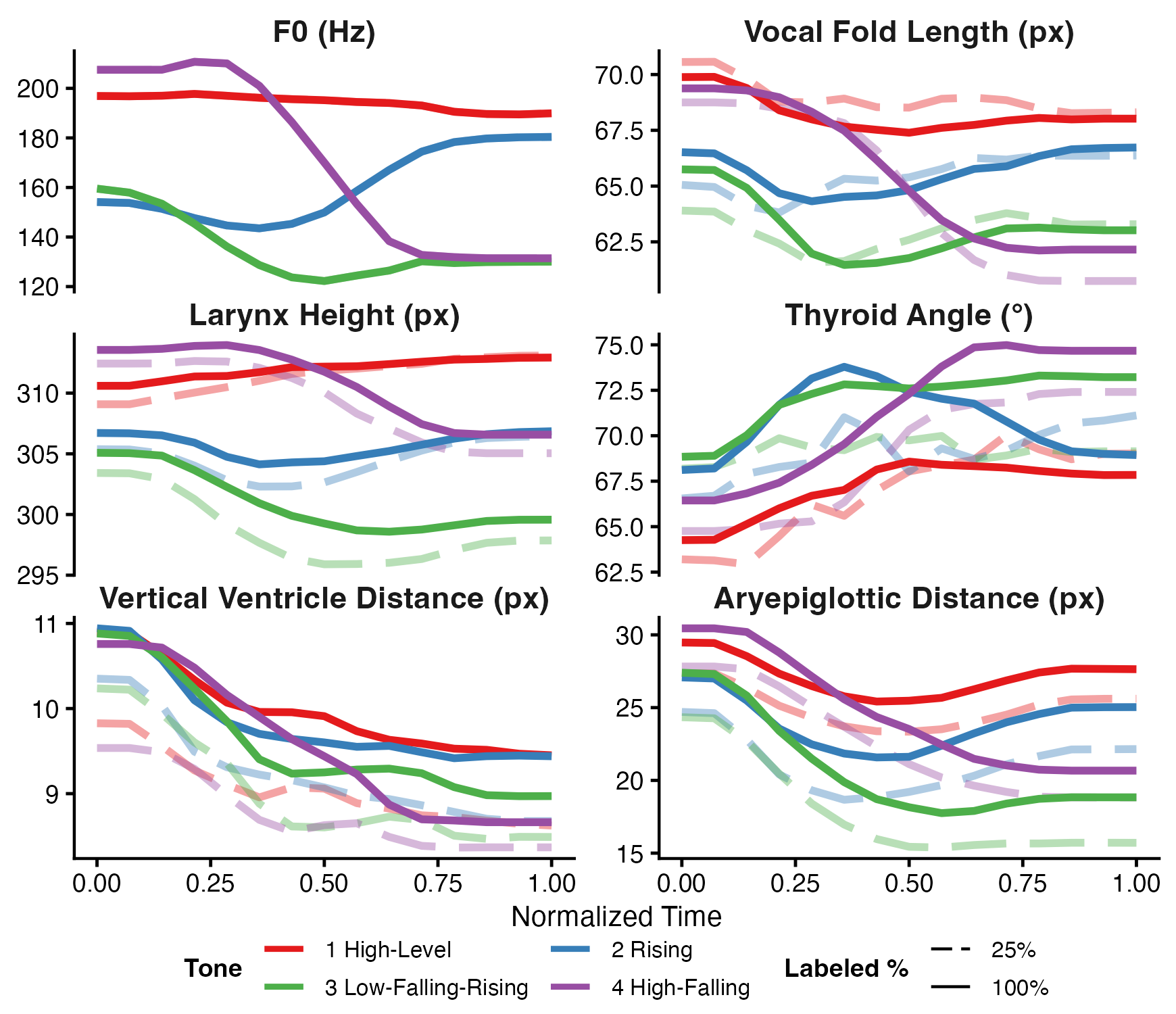}
  \vspace{-20pt}
  \caption{F0 and laryngeal dynamics of Mandarin tones by labeled data \% (25\%: transparent dashed; 100\%: solid) }
  \label{fig:mand}
  \vspace{-10pt}
\end{figure}
Figure \ref{fig:mand} illustrates the grand-averaged time course of f0 and five laryngeal variables across the four Mandarin tones. The trajectories for the 25\% and 100\% labeled-data conditions are largely similar, except for some discrepancies for the thyroid angle measure, suggesting that additional annotations may be needed for this variable. In addition, all laryngeal variables exhibit tone-specific differences. Our results show that dynamical vocal fold length changes can be successfully analyzed from mid-sagittal real-time MRI, and that vocal fold length closely tracks f0. The larynx height also mimics f0, consistent with previous reports \cite{moisik2014study,ewan1974measuring}. This measure may be considered as reflecting a synergistic component of f0, or, as \cite{nissenbaum2010tones} suggests, an relatively independent articulatory representation of pitch register. Our results further extends previous laryngeal studies \cite{moisik2014study,oh2018act,lee2018prosodic}, by showing that real-time MRI can effectively capture intrinsic laryngeal dynamics underlying tone production, as reflected by the thyroid tilt measure. The thyroid tilt angle seems to be noisier than the other measures but remains informative: higher-pitched portions of Tone 1, 2 and 4 generally show smaller angle than lower-pitched portions of Tone 2, 3 and 4, likely indicating forward tilting of thyroid cartilage for vocal fold lengthening and pitch elevation \cite{zhang2016cause,honda1995laryngeal}. How extrinsic laryngeal components like larynx height and other intrinsic laryngeal components synergize to influence vocal fold length and pitch regulation in tone and intonation production remains an open question. If f0 is the target for tone \cite{gao2009gestural,mucke2012coupling}, we would expect greater variability for lower-level motor components than the more stable f0 tonal goals. Speaker-level analyses with more sophisticated statistical and computational modeling, are needed to address this issue.

Real-time MRI further enables us to capture spatiotemporal patterns of laryngeal constrictions. Both vertical ventricle and aryepiglottic distance measures decrease over time, especially in the initial portion, likely reflecting pharyngeal or laryngeal constriction in /a/. However, tone-specific differences remain evident: Tones 3 and 4 show a larger reduction in both measures at low f0 towards the syllable end, indicating greater laryngeal constriction. The constriction effect appears to extend broadly along the laryngeal tube, affecting both the middle ventricle and the upper vestibular regions. These findings are consistent with previous acoustic, ultrasonic and laryngoscopic studies showing the occurrence of laryngeal constriction, or creaky voice in Mandarin low tones \cite{moisik2014study,kuang2013phonation}. Moreover, \cite{moisik2014study} observes that laryngeal constriction is often accompanied by a higher larynx. They propose two strategies for low-tone production: (1) larynx raising with a constricted laryngeal tube (tense, harsh, and creaky voice), and (2) larynx lowering with an elongated laryngeal tube (breathy or modal voice). However, our results seem to indicate laryngeal constriction with a lowered larynx in low tones, e.g, for Tone 3. These differences likely reflect speaker-specific motor strategies for laryngeal constrictions. Speaker-specific analyses with a larger dataset could further elucidate this issue and facilitate the development of a theory of laryngeal constriction dynamics in tone and intonation contrasts, as well as phonation and voicing distinctions \cite{zhang2025sentence,kuang2013phonation,edmondson2006valves,zhang2023stop,zhang2020role}.

\section{Conclusion}
This study presents a larynx segmentation and analysis pipeline for mid-sagittal real-time MRI using Mask2Former with supervised learning plus semi-supervised refinement. Our results show that sufficient segmentation can be achieved with $\sim$33-79 annotations per participant (25\%-60\% of the 794 labeled samples / 6 participants) using a 5\% marginal gain threshold, after which gains diminish. Semi-supervised learning modestly improves performance in mid- to low-data regimes, but gains are small and occasionally negative. A sample phonetic experiment on Mandarin tones shows the potential of this approach to capture various fine-grained spatiotemporal laryngeal dynamics, including intrinsic and extrinsic f0 mechanisms and laryngeal constriction. The proposed pipeline offers new opportunities to study laryngeal dynamics in various linguistic contrasts such as voicing, tone, and phonation types.
\section{Acknowledgments}
This research is supported by the U.S. National Science Foundation under Grant No. NSF IIS 2311676. We also thank Dani Byrd and Khalil Iskarous for insightful discussion.

\section{Generative AI Use Disclosure}
Generative AI tools are used to aid in proofreading.  All substantive contents remain the authors’ own.
\bibliographystyle{IEEEtran}
\bibliography{mybib}

\end{document}